\documentclass{article}
\usepackage[utf8]{inputenc}

\usepackage{pgfplots}       

\pgfplotsset{compat=1.18}

\usepackage{bm}

\usepackage{geometry}
\usepackage{graphicx}
\usepackage{microtype}

\usepackage[citestyle=authoryear, backend=biber, sorting=nyt, natbib=true, url=false, doi=false]{biblatex}
\usepackage{amsmath}
\usepackage{mathrsfs}
\usepackage{amssymb} 
\usepackage{nicefrac}  
\usepackage{float} 
\usepackage{amsthm} 

\usepackage[pdfencoding=auto]{hyperref} 

\usepackage{xcolor} 
\usepackage{threeparttable}
\usepackage{thmtools} 

\declaretheorem[name=Hypothesis, preheadhook={}]{hyp} 

\usepackage{cleveref} 
\crefname{hyp}{hypothesis}{hypotheses} 
\Crefname{hyp}{Hypothesis}{Hypotheses} 

\usepackage{ragged2e} 

\usepackage{booktabs} 
\usepackage{multirow} 
\usepackage{makecell}

\usepackage{algorithm}
\usepackage{algpseudocode}

\algnewcommand{\IfThen}[2]{
	\State \algorithmicif\ #1\ \algorithmicthen\ #2}
\algnewcommand{\LineComment}[1]{\State \(\triangleright\) #1}

\algnewcommand{\InlineFor}[2]{
	\State \algorithmicfor\ #1\ \algorithmicendfor\ #2}

 \makeatletter
\AfterEndEnvironment{algorithm}{\let\@algcomment\relax}
\AtEndEnvironment{algorithm}{\kern2pt\hrule\relax\vskip3pt\@algcomment}
\let\@algcomment\relax
\newcommand\algcomment[1]{\def\@algcomment{\footnotesize#1}}

\renewcommand\fs@ruled{\def\@fs@cfont{\bfseries}\let\@fs@capt\floatc@ruled
  \def\@fs@pre{\hrule height.8pt depth0pt \kern2pt}%
  \def\@fs@post{}%
  \def\@fs@mid{\kern2pt\hrule\kern2pt}%
  \let\@fs@iftopcapt\iftrue}
\makeatother

\usepackage[parfill]{parskip} 

\usepackage{authblk}

\providecommand{\keywords}[1]
{
  \small	
  \textbf{\textit{Keywords---}} #1
}

\title{Learning to Select Edges: Symmetric-to-Asymmetric Generalization for Efficient $k$-Opt Local Search}

\author[1]{Bachtiar Herdianto\footnote{Corresponding author}}
\author[1]{Christine Solnon}

\date{\color{blue} 
      \nolinkurl{{{bachtiar.herdianto, christine.solnon}@insa-lyon.fr}}$^1$\\
}

\affil[1]{INSA Lyon, Inria, CITI, UR3720, Villeurbanne, France}

\begin{document}

\maketitle

\begin{abstract}
We propose a Graph Neural Network (GNN) that guides $k$-opt local search in LKH3 by identifying promising edges in an incumbent solution of the Vehicle Routing Problems (VRPs). The GNN learns to predict whether an incumbent edge also appears in a high-quality reference solution. LKH3 preferentially starts moves by removing non-preserved edges, while a stochastic release rule allows a preserved edge to be removed first. We train the selector on the symmetric CVRP and evaluate it on various benchmarks spanning symmetric and asymmetric variants of the CVRP, the Traveling Salesman Problem (TSP), and VRP with Time Windows (VRPTW). We examine how edge preservation affects search behavior and assess solution quality at the time limit  using the final gap to the best-known solution, and throughout the run using the primal integral. The proposed mechanism improves the baseline across all six routing variants, achieving both a lower mean primal integral and a smaller mean gap to the best-known solution.
\end{abstract}


\section{Introduction}
\label{sec:introduction}
    Vehicle Routing Problems (VRPs) are fundamental combinatorial optimization problems with extensive practical applications \citep{laporte2009fifty}. Their $\mathcal{NP}$-hard complexity poses substantial computational challenges, particularly for the Capacitated Vehicle Routing Problem (CVRP), despite decades of methodological advances \citep{toth2014vehicle}. Recent developments in Machine Learning (ML) offer opportunities to enhance traditional optimization algorithms through learned search guidance \citep{bengio2021machine}.

    ML-based combinatorial optimization encompasses end-to-end learning, learning from problem characteristics, and learning from repeated optimization decisions \citep{bengio2021machine}. The latter is particularly relevant to local search, where learned information can guide neighborhood exploration. Graph-based approaches have been applied to edge prediction \citep{joshi2019efficient}, local search guidance \citep{hudson2022graph}, and candidate-set enhancement in Lin--Kernighan--Helsgaun (LKH) through NeuroLKH \citep{xin2021neurolkh}. Other studies investigate learned 2-opt and 3-opt strategies \citep{ma2021learning} and local-search control \citep{falkner2022learning}. Hybrid approaches further incorporate learning into established optimization frameworks, including learning-to-delegate \citep{li2021learning} and solution-segment identification \citep{ouyang2025learningsegmentvehiclerouting}. Recent developments also explore edge-based Transformer representations \citep{ijcai2025p954} and asymmetry-aware distance modeling \citep{Kwon2021MatrixEncoding,yi2026radar}. Despite these advances, existing methods mainly focus on solution construction, candidate selection, or neighborhood control, with less attention to preserving valuable edges in the current best solution. This motivates investigating GNN-based edge preservation as a strategy to guide $k$-opt search in LKH.

    \subsection{Problem Definition}
    \label{subsec:problem-definition}
    
        In the symmetric CVRP, a fleet of vehicles with capacity $Q$ serves customers $V_c=\{1,\ldots,n\}$ from depot $0$. Customer $i$ has demand $q_i$, and travel costs satisfy $c_{ij}=c_{ji}$. The objective is to minimize the total cost of depot-to-depot routes that visit each customer exactly once and respect vehicle capacity. Adding customer service windows $[e_i,l_i]$ gives the CVRPTW. Requiring a single tour and removing the capacity constraint gives the Traveling Salesman Problem (TSP). We also study the asymmetric versions of these three problems (ACVRP, ACVRPTW, and ATSP), in which travel costs may depend on direction ($c_{ij}\neq c_{ji}$).

    \subsection{Research Questions and Contributions}
    \label{subsec:research-question-and-contributions}
        This study investigates whether preserving good incumbent edges can effectively guide $k$-opt local search. Specifically, we address the following research questions:

        \begin{itemize}
            \item Can a GNN-based guidance mechanism identify promising incumbent edges to preserve during exploitation mechanism?
            \item Does GNN-based guidance edge preservation improve solution quality and computational efficiency compared with baseline LKH3 and other end-to-end learning-based solvers?
            \item How well does a selector trained on the symmetric CVRP guide search on routing problems with asymmetric costs or time windows?
        \end{itemize}

        Our contributions are threefold. First, we develop a GNN that scores incumbent edges using training labels that indicate whether each edge also occurs in a high-quality reference solution. Second, we use these scores to guide the first edge deletion in a $k$-opt move. Selected edges receive soft protection, and a tabu-inspired stochastic release rule allows LKH to remove a protected edge first. Third, we evaluate the proposed method across symmetric and asymmetric routing variants and different instance sizes, comparing its solution quality and computational efficiency with baseline.
        
        The remainder of this paper is organized as follows. \Cref{sec:baseline-metaheuristics} introduces the baseline algorithm, followed by the proposed method in \Cref{sec:proposed-method}. \Cref{sec:generalization} discusses applicability across routing variants, while \Cref{sec:computational-experiment} presents the computational evaluation. Finally, \Cref{sec:conclusion} concludes the study.

\section{Baseline Metaheuristics}
\label{sec:baseline-metaheuristics}

    Local search iteratively improves incumbent solutions through neighborhood modifications \citep{Prodhon2016}. A well-known approach is $k$-opt, which removes $k$ tour edges and reconnects the resulting paths to obtain alternative solutions. This study uses LKH \citep{helsgaun2017extension} as the baseline metaheuristic. LKH extends classical $k$-opt via sequential edge exchanges, using candidate sets to restrict reconnection choices and gain and feasibility criteria to guide exploration. Building upon this framework, our method introduces GNN-guided preservation hybrid mechanism of selected incumbent solution edges. 

\section{The GNN-Guided Edge Solution Selector}
\label{sec:proposed-method}

\begin{figure}[htbp]
    \centering
    \includegraphics[width=1\textwidth]{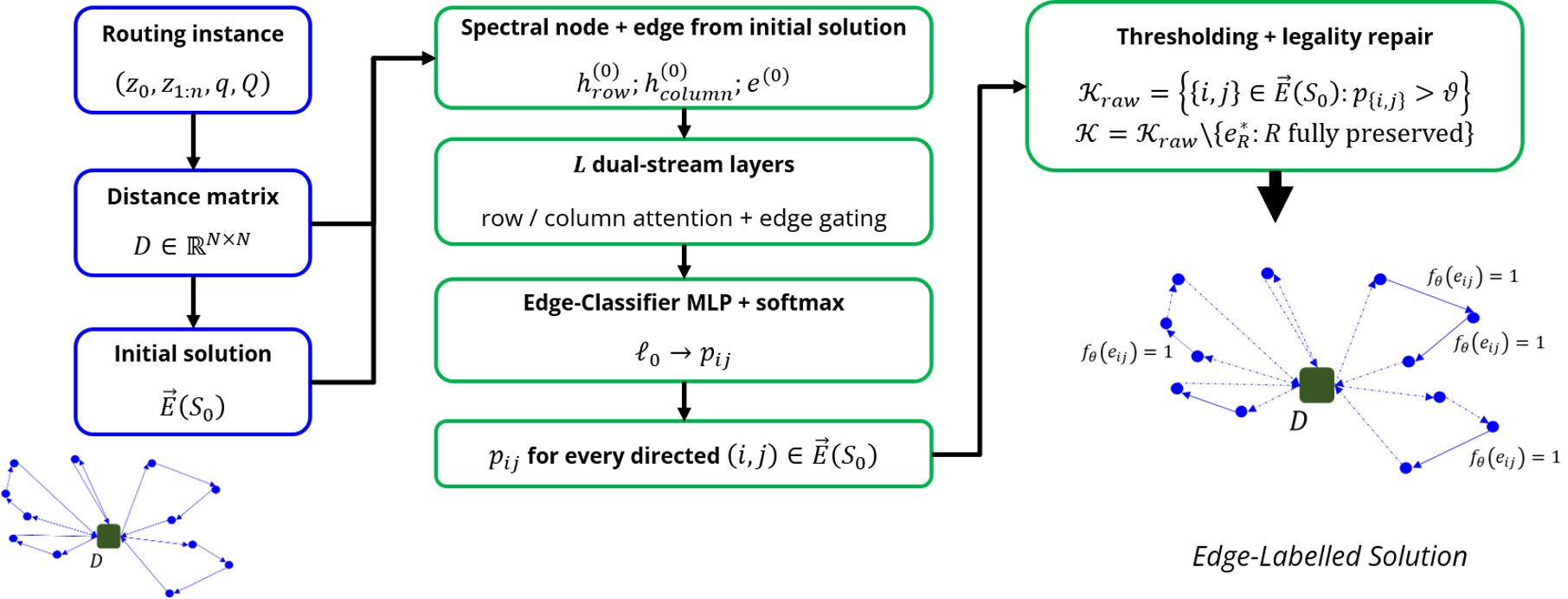}
    \caption{Overview of the proposed mechanism.} \label{fig:overview}
\end{figure}

    Let $E(S_0)$ denote the arcs traversed by the incumbent $S_0$ from the first LKH3 trial. The selector $f_\theta$ scores each arc in both directions, giving the set
    \begin{equation}
        \vec{E}(S_0) = E(S_0) \cup \{(j,i) : (i,j)\in E(S_0)\}.
        \label{eq:scored-pairs}
    \end{equation}
    For example, when $S_0=\langle 0,4,2,7,0\rangle$, $\vec{E}(S_0)$ contains the four traversed arcs and their reverses $(4,0)$, $(2,4)$, $(7,2)$, and $(0,7)$. The scores for $(4,2)$ and $(2,4)$ inform one preservation decision for the two possible directions of $\{2,4\}$. Let $E_{\mathrm{u}}(S_0)=\{\{i,j\}:(i,j)\in E(S_0)\}$ denote the underlying undirected connections. The selector learns which of these also occur in a high-quality reference solution $S^\star$. As shown in \Cref{fig:overview}, thresholding and route-level repair yield a keep set $\mathcal{K}\subseteq E_{\mathrm{u}}(S_0)$ that guides the choice of the first edge to remove in a $k$-opt move.

    \subsection{How The GNN Represents The Routing Instance}
    \label{subsec:node-edge-architecture}

        For the Euclidean TSP, \cite{joshi2019efficient} use node coordinates and pairwise Euclidean distances as features. On road networks, detours can make travel distances exceed straight-line distances, and one-way streets can make costs depend on direction. Following \cite{Kwon2021MatrixEncoding}, we represent travel costs by a matrix $\mathbf{D}\in\mathbb{R}^{N\times N}$, where $D_{ij}$ is the cost of traveling from $i$ to $j$. This representation accommodates both non-Euclidean distances and asymmetric costs. We extend the dual-stream node encoder with a learned representation for each ordered pair. The architecture has three components:
        \begin{enumerate}
            \item A dual-stream node encoder~\citep{Kwon2021MatrixEncoding},
            \item A learned edge-representation module, and
            \item An edge-classification decoder~\citep{kool2022deep,joshi2019efficient}.
        \end{enumerate}
        
        \paragraph{Three-stream representation.}
            The model maintains three complementary representations: departure nodes, arrival nodes, and their connecting edges. Each representation consists of learned numerical features that summarize information relevant to the routing problem. The departure representation describes a node in terms of its outgoing connections, while the arrival representation describes its incoming connections. The edge representation captures the relationship between a particular pair of nodes, including their travel cost and the surrounding route structure. At encoder layer $\ell$, these representations are denoted by $\mathbf{h}^{(\ell)}_{\mathrm{row}}$, $\mathbf{h}^{(\ell)}_{\mathrm{col}}$, and $\mathbf{e}^{(\ell)}$, respectively. Their mechanims can be summarized as
            
            \begin{equation}
                \begin{aligned}
                \bar{\mathbf{h}}^{(\ell+1)}_{\mathrm{row}}
                &=
                    \mathscr{F}_{\mathrm{row}}
                    \left(
                        \mathbf{h}^{(\ell)}_{\mathrm{row}},
                        \mathbf{h}^{(\ell)}_{\mathrm{col}},
                        \mathbf{C}^{(\ell)}
                    \right),\\[4pt]
                \bar{\mathbf{h}}^{(\ell+1)}_{\mathrm{col}}
                &=
                    \mathscr{F}_{\mathrm{col}}
                    \left(
                        \mathbf{h}^{(\ell)}_{\mathrm{col}},
                        \bar{\mathbf{h}}^{(\ell+1)}_{\mathrm{row}},
                        (\mathbf{C}^{(\ell)})^\top
                    \right),\\[4pt]
                \mathbf{e}^{(\ell+1)}
                &=
                \mathscr{G}
                    \left(
                        \bar{\mathbf{h}}^{(\ell+1)}_{\mathrm{row}},
                        \bar{\mathbf{h}}^{(\ell+1)}_{\mathrm{col}},
                        \mathbf{e}^{(\ell)}
                    \right),
                \end{aligned}
                \label{eq:three_stream_update}
            \end{equation}
            where $\mathscr{F}_{\mathrm{row}}$ and $\mathscr{F}_{\mathrm{col}}$ represent the two attention-based node updates, and $\mathscr{G}$ denotes the edge-update function. The matrix $\mathbf{C}^{(\ell)}$ provides the cost-related information used by the attention mechanism. The first layer uses the original cost matrix, whereas subsequent layers may use information derived from the learned edge representations. The updated edge information is also summarized and returned to the node representations, allowing node and edge information to reinforce each other across successive layers.
            
            By distinguishing departure and arrival relationships, the architecture can represent both symmetric and asymmetric travel costs. This is particularly relevant for asymmetric routing problems, where the cost of traveling from $i$ to $j$ may differ from the reverse direction.

    \subsection{Initializing The Node Representations}
    \label{subsec:svd-init}
        The initial node representations are obtained using Singular Value Decomposition (SVD), which extracts structural information directly from the travel-cost matrix without requiring geographical coordinates~\citep{Kwon2021MatrixEncoding}. Specifically, a truncated SVD approximates the cost matrix as

        \begin{equation}
            \mathbf{D} \approx \mathbf{U}_k \mathbf{\Sigma}_k \mathbf{V}_k^\top,
        \label{eq:svd}
        \end{equation}
        where $\mathbf{U}_k$ and $\mathbf{V}_k$ describe the dominant row and column patterns of the cost matrix, respectively, while $\mathbf{\Sigma}_k$ contains their corresponding singular values. These are then used to construct the initial departure and arrival representations:

        \begin{equation}
            \begin{aligned}
            \mathbf{h}^{(0)}_{\mathrm{row}}
            &=
                \left(
                    \mathbf{U}_k\mathbf{\Sigma}_k^{1/2}
                \right)
                \mathbf{W}_{\mathrm{row}}
                +
                \mathbf{b}_{\mathrm{row}},\\[4pt]
            \mathbf{h}^{(0)}_{\mathrm{col}}
            &=
                \left(
                    \mathbf{V}_k\mathbf{\Sigma}_k^{1/2}
                \right)
                \mathbf{W}_{\mathrm{col}}
                +
                \mathbf{b}_{\mathrm{col}},
            \end{aligned}
        \end{equation}
        where $\mathbf{W}_{\mathrm{row}}$, $\mathbf{W}_{\mathrm{col}}$ and their corresponding biases are learned during training.
        
        In short, SVD provides an initial description of how each node relates to the overall routing network. Unlike coordinate-based representations, this approach can accommodate general cost matrices, including non-Euclidean and asymmetric instances. For capacitated routing problems, the model additionally incorporates normalized customer demands and depot information into the initial node representations. These features help distinguish customers with different capacity requirements. The separate row and column representations also allow the model to retain differences between outgoing and incoming cost patterns, providing a common representation for symmetric and asymmetric problems.
            
    \subsection{Updating Nodes and Edges}
    \label{subsec:edge-gating}
        Following the node updates, the model refines the representation of each edge using information from its departure node, arrival node, and previous edge representation. For an edge $(i,j)$, these features are combined as

        \begin{equation}
            \mathbf{x}_{ij}
            =
                \left[
                \bar{\mathbf{h}}^{(\ell+1)}_{\mathrm{row},i}
                \;\Vert\;
                \bar{\mathbf{h}}^{(\ell+1)}_{\mathrm{col},j}
                \;\Vert\;
                \mathbf{e}^{(\ell)}_{ij}
                \right],
        \end{equation}
        where $\Vert$ denotes concatenation. The edge representation is updated through a GRU-style gating mechanism:
        
        \begin{align}
            \mathbf{g}_{ij}
            &=
                \sigma
                \left(
                    \mathbf{W}_g\mathbf{x}_{ij} + \mathbf{b}_g
                \right),
                \label{eq:gate_nov}\\[4pt]
            \tilde{\mathbf{e}}_{ij}
            &=
                \mathrm{ReLU}
                \left(
                    \mathbf{W}_c\mathbf{x}_{ij} + \mathbf{b}_c
                \right),
                \label{eq:candidate_nov}\\[4pt]
            \mathbf{e}^{(\ell+1)}_{ij}
            &=
                \mathrm{LayerNorm}
                \left(
                    \mathbf{g}_{ij} \odot \tilde{\mathbf{e}}_{ij} + (1-\mathbf{g}_{ij}) \odot \mathbf{e}^{(\ell)}_{ij}
                \right),
            \label{eq:gru_update_nov}
        \end{align}
        where $\sigma$ is the sigmoid function and $\odot$ denotes element-wise multiplication. The gating mechanism determines how much previously learned information should be retained and how much should be replaced by updated information. In this way, the importance of an edge is assessed using both its existing characteristics and the broader routing structure.
        
        This differs from evaluating edges solely by their travel costs. Two edges with similar costs may receive different representations because they connect nodes with different characteristics or belong to different route structures. The resulting edge representations therefore provide additional information for estimating which incumbent edges are promising for preservation.

    \subsection{How An Incumbent Edge Receives A Score}
        After $L$ encoder layers, the model combines the learned node and edge representations to estimate a preservation probability for each evaluated edge. For a directed pair $(i,j)$, the classification features are

        \begin{equation}
            \mathbf{z}_{ij}
            =
            \left[
                \mathbf{h}^{(L)}_{\mathrm{row},i}
                \;\Vert\;
                \mathbf{h}^{(L)}_{\mathrm{col},j}
                \;\Vert\;
                \mathbf{e}^{(L)}_{ij}
                \;\Vert\;
                D_{ij}
                \;\Vert\;
                \mathbf{h}_{G}
            \right],
        \end{equation}
        where $\mathbf{h}_{G}$ summarizes the overall graph. This summary is obtained from the learned node representations and, for capacitated routing models, also incorporates information about the depot. A \textit{multilayer perceptron} (MLP) converts these features into two classification scores, corresponding to preserving or not preserving the edge. The preservation probability is obtained as
        
        \begin{equation}
            p_{ij}
            =
                \operatorname{softmax}
                \left(
                    \nicefrac{ \mathrm{MLP}_{\mathrm{cls}}(\mathbf{z}_{ij})}{T}
                \right)_{\mathrm{keep}},
        \end{equation}
        where $T$ is a learned scaling parameter.
        
        Note that the decoder evaluates only edges belonging to the incumbent solution $S_0$, rather than considering every possible edge as a preservation candidate. The encoder nevertheless processes the cost matrix and maintains representations of node pairs throughout the graph. This distinction allows the model to use information from the broader routing network while concentrating its final decisions only on edges that are already present in the incumbent solution.

    \subsection{Training Mechanism}
        The edge selector $f_{\theta}$ is trained through supervised binary classification. For each edge in the incumbent solution $S_0$, the training label indicates whether that edge also belongs to a high-quality reference solution $S^\star$. We train with a class-weighted focal loss~\citep{Lin2017FocalLoss}, using focal exponent $\gamma=2$. The class weights account for differences in the frequencies of shared and unshared edges. The focal term gives less weight to examples the model already classifies confidently and correctly. Training proceeds in two stages. We first train on CVRP instances of size $N=100$. We then select the checkpoint with the highest validation precision and continue training on instances of size $N=1{,}000$. Precision measures the proportion of edges predicted positive that also occur in the reference solution. This measure is relevant to preservation because a false positive gives protection to an incumbent edge that the reference solution omits.

\begin{figure}[htbp]
    \centering
    \includegraphics[width=1\textwidth]{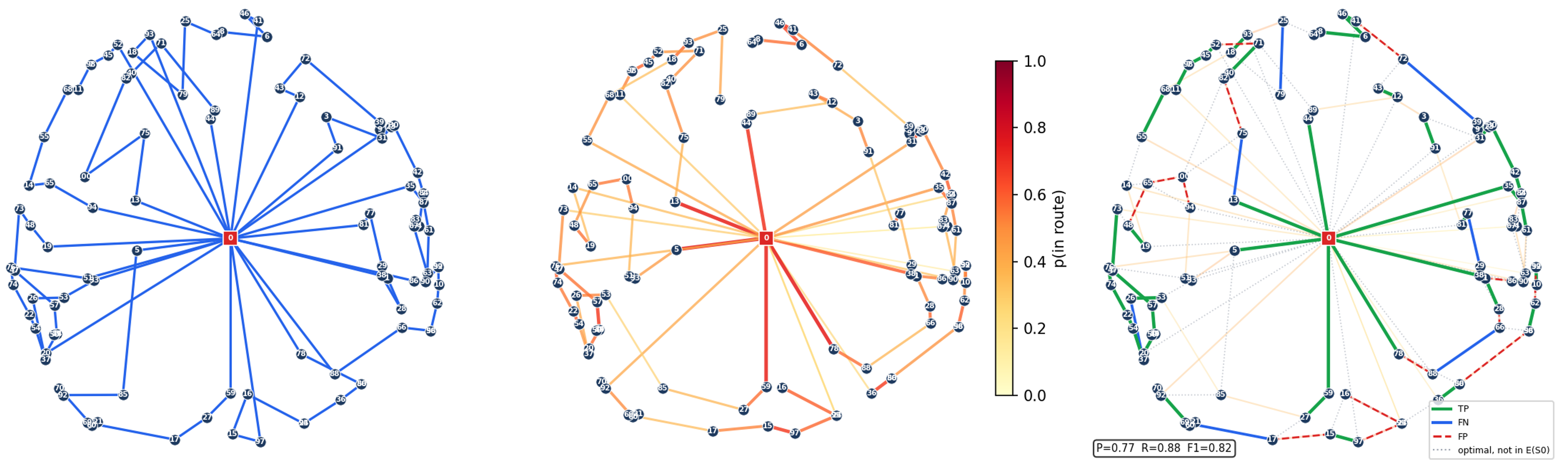}
    \caption{Edge-preservation predictions for one routing instance. The left panel shows the reference solution $S^\star$, and the center panel shows the predicted preservation for incumbent edges. In the right panel, green edges are shared edges for preservation, blue edges are shared edges the selector missed, and dashed red edges were selected but are absent from $S^\star$. Dotted gray edges belong to $S^\star$ and are absent from $S_0$.}
    \label{fig:heatmap}
\end{figure}

        \paragraph{Model Inference.}
            Given $S_0$, the decoder assigns a score $p_{ij}$ to each ordered pair $(i,j)\in\vec{E}(S_0)$.
            Prediction accuracy is evaluated using precision, defined as $\mathrm{TP}/(\mathrm{TP}+\mathrm{FP})$, which measures the proportion of predicted protected edges that also belong to the ground-truth solution, as illustrated in \Cref{fig:heatmap}. 
            When the baseline considers an edge in $\mathcal{K}$ as the first edge to break, it draws $\mathcal{R}\sim U(0,1)$. If $\mathcal{R}>\rho_{\mathrm{rel}}/100$, the baseline may use that edge to start the move. Otherwise, it skips that starting choice. The probability of release is therefore $1-\rho_{\mathrm{rel}}/100$.

    \subsection{Thresholding and Decision Repair} 
    \label{subsec:threshold_repair}
        During inference, the $f_{\theta}$ estimates preservation probabilities for edges in $S_0$. 
        For each incumbent connection $e=\{i,j\}\in E_{\mathrm{u}}(S_0)$, the selector combines the directional scores $p_{ij}$ and $p_{ji}$ into a single preservation score $p_e$. Applying the threshold $\vartheta$ gives the preliminary keep set
        \begin{equation}
            \mathcal{K}_{\mathrm{raw}}
            = \{e\in E_{\mathrm{u}}(S_0) : p_e>\vartheta\}.
        \end{equation}
        Selecting too many prohibited edges may unnecessarily restrict subsequent local search. Therefore, a repair procedure checks whether all edges of a route have been selected for prohibition. For each fully prohibited route $R$, the edge with the lowest preservation probability is identified through
        $
            e_R^\star
            =
            \arg\min_{e\in R\cap\mathcal{K}_{\mathrm{raw}}} p_e
        $.
        The final prohibited set is then
        \begin{equation}
            \mathcal{K}
            =
            \mathcal{K}_{\mathrm{raw}}
            \setminus \left\{ e_R^\star: R \text{ is fully prohibited} \right\}.
        \end{equation}
        
        Thus, the repair procedure prevents complete prohibition of nondegenerate routes and retains opportunities for further exploration. The resulting set $\mathcal{K}$ is transferred to the baseline solver as search guidance. 
        During subsequent exploration, the mechanism discourages initial edge-breaking decisions involving prohibited edges, while allowing exceptions through aspiration mechanism.

\section{Generalization}
\label{sec:generalization}
    As summarized in \Cref{fig:overview}, rather than constructing complete solutions, the selector $f_{\theta}$ identifies promising incumbent edges for preservation during subsequent local search. The architectural basis for this generalizability lies in three components: dual-stream attention (\Cref{subsec:node-edge-architecture}), SVD-based node initialization (\Cref{subsec:svd-init}), and learned edge representations (\Cref{subsec:edge-gating}). First, dual-stream attention considers outgoing and incoming travel costs, allowing the model to distinguish between departure and arrival relationships. Second, SVD-based initialization captures the overall cost structure of the routing network, describing how each node relates to others. Finally, learned edge representations combine node characteristics with edge-specific information to identify incumbent edges that are promising for preservation. Together, these components provide a common representation for symmetric and asymmetric routing problems. In symmetric variants, such as CVRP and TSP, travel costs are identical in both directions, whereas asymmetric variants, including ACVRP and ATSP, involve direction-dependent costs. The architecture can represent these differences without requiring structural modifications, provided that directional information is retained during inference and search control. The same principle extends to variants with different constraints. Compared with CVRP, TSP removes vehicle capacity constraints, while CVRPTW introduces time-window restrictions. Since the selector guides edge preservation rather than enforcing feasibility, the underlying LKH solver handles the corresponding problem-specific constraints. Nevertheless, successful generalization depends on whether the learned edge-preservation patterns remain effective across different problem structures. This generalizability properties is evaluated through computational experiments in \Cref{sec:computational-experiment}.

\section{Computational Experiment}
\label{sec:computational-experiment}
    We used the C implementation of LKH3 as the baseline and implemented the GNN edge selector $f_{\theta}$ in Python\footnote{The source code will be available in our GitHub repository upon acceptance.}. The proposed hybrid solver: Guided-LKH3 scores the edges of the initial solution and preferentially removes unprotected edges when starting a $k$-opt move. All experiments ran on a 64-bit Debian GNU/Linux 12 system with 16 virtual AMD CPU cores, 62~GB of RAM, and an NVIDIA L40 GPU. For each instance of dimension $N$, all solvers used the similar computational budget: $T_{\max}=2.4 \times N$ seconds for CVRP and VRPTW, including their asymmetric variants, and $T_{\max}=0.6 \times N$ seconds for TSP and ATSP. To account for randomness nature of the algorithms~\citep{matsumoto1998mersenne}, we ran each solver five times per instance, setting the seed for run $r$ to $r-1$. The \textit{final gap} measures the percentage deviation of the best solution found by $T_{\max}$ from the Best-Known Solution (BKS) value. The \textit{primal integral} (PI)~\citep{berthold2013measuring} averages the gap to the same BKS over the full refinement budget, prioritizing earlier improvements.


    \paragraph{Experiment setup.}
        The GNN uses a dual-stream attention architecture with four encoder layers, 256-dimensional hidden embeddings, and 32-dimensional edge embeddings. A rank-16 Singular Value Decomposition initializes the node embeddings. For binary edge classification, we set $\gamma=2$ and use a dropout rate of $0.1$. We train the selector $f_{\theta}$ using a two-stage supervised curriculum. In the first stage, we train on CVRP instances of size $N=100$ from~\citep{kool2022deep}, using 10 nearest neighbors per node, a batch size of 32, and a learning rate of $10^{-4}$ for up to 500 epochs. In the second stage, we continue training on 200-node subgraphs of CVRP instances of size $N=1000$ generated following~\citep{queiroga202110}. We use 15 nearest neighbors per node, reduce the batch size to 16, and lower the learning rate to $5\times10^{-5}$ for up to 1500 additional epochs. For evaluation, we obtain the symmetric CVRP and VRPTW instances and their BKS values from CVRPLIB\footnote{\url{http://vrp.galgos.inf.puc-rio.br/index.php/en/}}. The official LKH3 website\footnote{\url{http://webhotel4.ruc.dk/~keld/research/LKH-3/}} provides the ACVRP and symmetric TSP instances and their BKS values, as well as the BKS values for ATSP. The ATSP instances come from the Amazon benchmark~\citep{Merchan2024}. For asymmetric VRPTW, we use the instances published by ORTEC\footnote{\url{https://github.com/ortec/euro-neurips-vrp-2022-quickstart/tree/main/instances}}.
        


\begin{table}[!tbp]
    \centering
    \caption{CVRP results by instance size: mean gap to BKS and PI (both in \% ), with $T_{\max}=2.4 \times N$~sec for number of customer nodes $N$.}
    \label{table:sym-vrp}
    \setlength{\tabcolsep}{4pt}
    \scalebox{0.78}{%
        \begin{tabular}{l cc cc cc cc}
            \toprule
            \multirow{2}{*}{\makecell{\textbf{Instance} \\ \textbf{Size}}}
            & \multicolumn{2}{c}{\textbf{LKH3}}
            & \multicolumn{2}{c}{\textbf{NeuroLKH}}
            & \multicolumn{2}{c}{\textbf{NeuroLS}}
            & \multicolumn{2}{c}{\textbf{Guided-LKH3}} \\
            \cmidrule(lr){2-3} \cmidrule(lr){4-5}
            \cmidrule(lr){6-7} \cmidrule(lr){8-9}
            & \textbf{Gap to BKS} & \textbf{PI}
            & \textbf{Gap to BKS} & \textbf{PI}
            & \textbf{Gap to BKS} & \textbf{PI}
            & \textbf{Gap to BKS} & \textbf{PI} \\
            \midrule
            100--500
            & 0.761 & 0.962 & 1.346 & 1.574
            & 4.996 & 4.571 & \textbf{0.713} & \textbf{0.898} \\
            501--800
            & 1.230 & 1.607 & 1.346 & 1.807
            & 5.764 & 5.223 & \textbf{1.150} & \textbf{1.538} \\
            801--1000
            & 1.585 & \textbf{2.127} & 1.898 & 2.521
            & 5.916 & 5.615 & \textbf{1.575} & 2.150 \\
            \midrule
            Average
            & 0.947 & 1.220 & 1.401 & 1.720
            & 5.257 & 4.819 & \textbf{0.895} & \textbf{1.164} \\
            \bottomrule
        \end{tabular}%
    }
\end{table}

    \subsection{Experiment on the Symmetric Instances}
    \label{subsec:experiment-symmetric}
        We evaluate Guided-LKH3 on 100 CVRP instances from the $\mathbb{X}$ instances~\citep{Uchoa2017} and 45 TSP instances from the $T_{n,m}$ instances~\citep{Hougardy2020}. All solvers use the same time limit for a given instance. We compare Guided-LKH3 with LKH3 and NeuroLKH~\citep{xin2021neurolkh} on both sets and with NeuroLS~\citep{falkner2022learning} on CVRP.

\begin{table}[!htbp]
    \centering
    \caption{TSP results by instance size, reporting the mean final gap
    to the BKS and PI (both in \%), with $T_{\max}=0.6N$~s,
    where $N$ is the number of nodes.}
    \label{table:sym-tsp}
    \setlength{\tabcolsep}{4pt}
    \scalebox{0.78}{%
        \begin{tabular}{l cc cc cc}
            \toprule
            \multirow{2}{*}{\makecell{\textbf{Instance} \\ \textbf{Size}}}
            & \multicolumn{2}{c}{\textbf{LKH3}}
            & \multicolumn{2}{c}{\textbf{NeuroLKH}}
            & \multicolumn{2}{c}{\textbf{Guided-LKH3}} \\
            \cmidrule(lr){2-3}
            \cmidrule(lr){4-5}
            \cmidrule(lr){6-7}
            & \textbf{Gap to BKS} & \textbf{PI}
            & \textbf{Gap to BKS} & \textbf{PI}
            & \textbf{Gap to BKS} & \textbf{PI} \\
            \midrule
            300--400
            & $\bm{0.00 \times 10^{-4}}$ & $\bm{0.30 \times 10^{-4}}$
            & $147.10 \times 10^{-4}$ & $210.73 \times 10^{-4}$
            & $\bm{0.00 \times 10^{-4}}$ & $0.36 \times 10^{-4}$ \\
            401--1000
            & $66.70 \times 10^{-4}$ & $83.52 \times 10^{-4}$
            & $105.00 \times 10^{-4}$ & $198.70 \times 10^{-4}$
            & $\bm{56.70 \times 10^{-4}}$ & $\bm{81.53 \times 10^{-4}}$ \\
            1001--6001
            & $\bm{0.00 \times 10^{-4}}$ & $\bm{2.34 \times 10^{-4}}$
            & $38.00 \times 10^{-4}$ & $77.94 \times 10^{-4}$
            & $\bm{0.00 \times 10^{-4}}$ & $3.55 \times 10^{-4}$ \\
            \midrule
            Average
            & $8.89 \times 10^{-4}$ & $11.62 \times 10^{-4}$
            & $129.33 \times 10^{-4}$ & $194.37 \times 10^{-4}$
            & $\bm{7.56 \times 10^{-4}}$ & $\bm{11.54 \times 10^{-4}}$ \\
            \bottomrule
        \end{tabular}%
    }
\end{table}

        As shown in \Cref{table:sym-vrp}, Guided-LKH3 achieves the lowest mean final gap to the BKS on CVRP. It reduces the mean final gap by 5.40\% relative to LKH3 and obtains a smaller gap on 62 of the 100 instances. \Cref{table:sym-tsp} shows that Guided-LKH3 also achieves the lowest mean final gap on TSP. The relative reduction is 14.96\%, although the absolute gain is small because the baseline gap is already near zero. Guided-LKH3 also achieves a lower mean PI than LKH3 on both benchmarks, indicating a smaller average gap during optimization. The left panel of \Cref{fig:convergence-cvrp} shows how the mean gap to the BKS evolves over time on CVRP. The left panel of \Cref{fig:convergence-tsp} shows the corresponding convergence curves for TSP.

    \subsection{Experiment on the Asymmetric Instances} 
    \label{subsec:experiment-asymmetric}
        We evaluate the proposed mechanism on 32 ACVRP instances from the Fischetti~\citep{Franceschi2005} and 162 ATSP instances from the $\mathbb{AMZ}$ instance~\citep{Merchan2024}. As shown in \Cref{table:asym-vrp}, Guided-LKH3 reduces the mean final gap to the BKS by 18.86\% and the mean PI by 8.9\% relative to LKH3 on ACVRP. It achieves a smaller final gap than LKH3 and a lower mean final gap than RADAR~\citep{yi2026radar}. 
        
\begin{table}[!htbp]
    \centering
    \caption{ACVRP results by instance size: mean gap to BKS and PI (both in \%), with $T_{\max}=2.4 \times N$~sec for number of customer nodes $N$.}
    \label{table:asym-vrp}
    \setlength{\tabcolsep}{4pt}
    \scalebox{0.75}{%
        \begin{tabular}{l cc cc cc}
            \toprule
            \multirow{2}{*}{\makecell{\textbf{Instance} \\ \textbf{Size}}}
            & \multicolumn{2}{c}{\textbf{LKH3}}
            & \multicolumn{2}{c}{\textbf{RADAR}}
            & \multicolumn{2}{c}{\textbf{Guided-LKH3}} \\
            \cmidrule(lr){2-3} \cmidrule(lr){4-5} \cmidrule(lr){6-7}
            & \textbf{Gap to BKS} & \textbf{PI}
            & \textbf{Gap to BKS} & \textbf{PI}
            & \textbf{Gap to BKS} & \textbf{PI} \\
            \midrule
            30--50
            & 0.100 & 0.205 & 3.042 & 3.717 & \textbf{0.094} & \textbf{0.193} \\
            51--70
            & 0.569 & 0.774 & 4.611 & 5.056 & \textbf{0.440} & \textbf{0.701} \\
            \midrule
            Average
            & 0.276 & 0.418 & 3.630 & 4.219
            & \textbf{0.224} & \textbf{0.384} \\
            \bottomrule
        \end{tabular}%
    }
\end{table}

\begin{figure}[!htbp]
    \centering
    \includegraphics[width=0.98\textwidth]{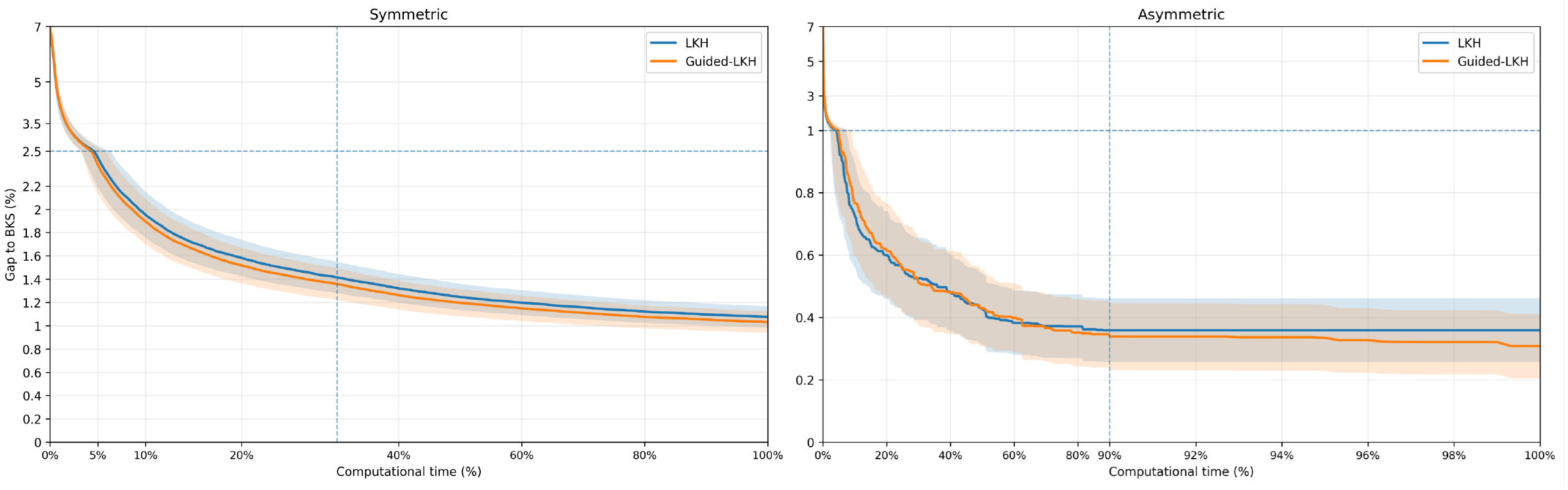}
    \caption{Convergence comparison between the proposed mechanism and the baseline on symmetric CVRP (left) and asymmetric ACVRP (right), showing average gap to BKS over computational budget. Shaded regions indicate variability among runs.} \label{fig:convergence-cvrp}
\end{figure}

\begin{figure}[!htbp]
    \centering
    \includegraphics[width=0.98\textwidth]{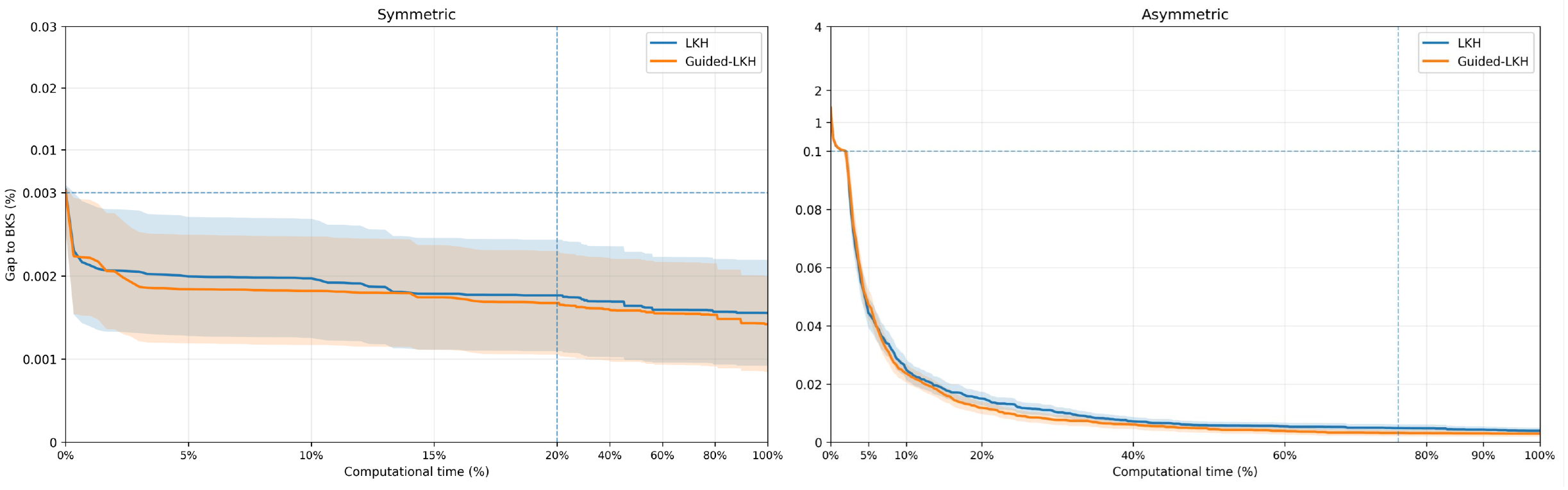}
    \caption{Convergence comparison between the proposed mechanism and the baseline on symmetric TSP (left) and asymmetric ATSP (right), showing average gap to BKS over computational budget. Shaded regions indicate variability among runs.} \label{fig:convergence-tsp}
\end{figure}

        As shown in \Cref{table:asym-tsp}, Guided-LKH3 reduces the mean final gap by 56.02\% and the mean PI by 34.0\% relative to LKH3 on ATSP. These relative reductions correspond to small absolute gains because the baseline gaps are near zero. \Cref{fig:convergence-cvrp} (right) shows how the mean gap to the BKS evolves on ACVRP, while \Cref{fig:convergence-tsp} (right) shows the corresponding convergence curves for ATSP.
        
\begin{table}[!htbp]
    \centering
    \caption{ATSP results by instance size, reporting the mean final gap
    to the BKS and PI (both in \%), with $T_{\max}=0.6N$~s,
    where $N$ is the number of nodes.}
    \label{table:asym-tsp}
    \setlength{\tabcolsep}{4pt}
    \scalebox{0.75}{%
    \begin{tabular}{l cc cc}
        \toprule
        \multirow{2}{*}{\makecell{\textbf{Instance} \\ \textbf{Size}}}
        & \multicolumn{2}{c}{\textbf{LKH3}}
        & \multicolumn{2}{c}{\textbf{Guided-LKH3}} \\
        \cmidrule(lr){2-3}
        \cmidrule(lr){4-5}
        & \textbf{Gap to BKS} & \textbf{PI}
        & \textbf{Gap to BKS} & \textbf{PI} \\
        \midrule
        90--185
        & $33.90 \times 10^{-4}$ & $88.18 \times 10^{-4}$
        & $\bm{23.90 \times 10^{-4}}$ & $\bm{55.27 \times 10^{-4}}$ \\
        186--221
        & $6.10 \times 10^{-4}$ & $21.64 \times 10^{-4}$
        & $\bm{0.40 \times 10^{-4}}$ & $\bm{15.04 \times 10^{-4}}$ \\
        \midrule
        Average
        & $11.79 \times 10^{-4}$ & $35.20 \times 10^{-4}$
        & $\bm{5.19 \times 10^{-4}}$ & $\bm{23.23 \times 10^{-4}}$ \\
        \bottomrule
    \end{tabular}
    }
\end{table}

    \subsection{Statistical Analysis}
    \label{subsec:statistical-analysis}
\begin{figure}[!htbp]
    \centering
    \includegraphics[width=0.98\textwidth]{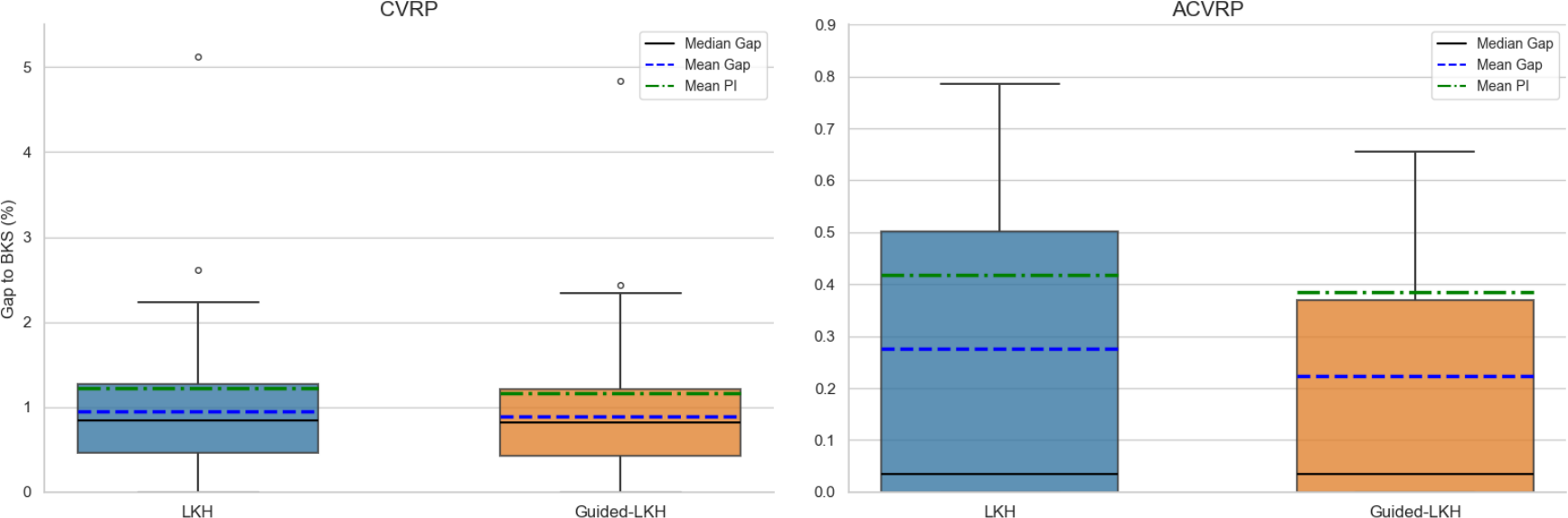}
    \caption{Distribution of the gaps to BKS for the proposed mechanism and the baseline on CVRP (left) and ACVRP (right). Dashed lines indicate mean values.} \label{fig:boxplot-cvrp} 
\end{figure}

        We employed the non-parametric one-sided Wilcoxon signed-rank test~\citep{JMLR:v7:demsar06a,zarate2025machine} to compare the baseline and proposed hybrid mechanism. For each instance, we compared the two solvers' final gaps averaged over five runs. The hypotheses were defined as follows:
        \setcounter{hyp}{-1}
        \begin{hyp} \label{hyp:a}
            No improvement over the baseline.
        \end{hyp}
        \begin{hyp} \label{hyp:b}
            Improvement over the baseline.
        \end{hyp}
        At the significance level of $\alpha=0.05$~\citep{zarate2025machine}, the one-sided paired Wilcoxon signed-rank tests indicate statistically significant improvements in final gaps for both CVRP and ACVRP, with $p$-values of 0.0007 and 0.0104, respectively. Guided-LKH3 also reduces the mean PI by 8.61\% and 8.93\%, respectively, relative to LKH3. The corresponding final-gap distributions are presented in \Cref{fig:boxplot-cvrp}. 

        For TSP and ATSP, we report descriptive results only, as the baseline final gaps are already close to zero. On TSP, Guided-LKH3 reduces the mean final gap by 12.25\% and the mean PI by 0.69\% relative to LKH3. On ATSP, the corresponding reductions are 55.51\% and 33.99\%, respectively. Despite these relative reductions, the absolute gains remain small on both benchmarks, with final gaps and PI values reported in units of $10^{-4}$.

    \subsection{Generalization on Solving the Time Windows Variant}
    \label{subsec:generalization-tw}
        Finally, we evaluate how well the selector $f_{\theta}$, trained on symmetric CVRP, generalizes to routing problems with additional time-window constraints. We consider 60 selected symmetric Gehring--Homberger instances with 800 or 1,000 customers~\citep{gehring1999parallel} and 100 asymmetric ORTEC instances with 190 to 695 customers~\citep{Kool2022EURO}. 

\begin{table}[!htbp]
    \centering
    \caption{VRPTW results: mean gap to BKS and PI (both in \%), with maximum for every runtime solver is $T_{\max}=2.4 \times N$~sec for number of customer nodes $N$.}
    \label{table:vrptw}
    \setlength{\tabcolsep}{4pt}
    \scalebox{0.77}{%
        \begin{tabular}{l c cc cc}
            \toprule
            \multirow{2}{*}{\textbf{Instance set}}
            & \multirow{2}{*}{\makecell{\textbf{Average} \\ \textbf{Runtime (sec)}}}
            & \multicolumn{2}{c}{\textbf{LKH3}}
            & \multicolumn{2}{c}{\textbf{Guided-LKH3}} \\
            \cmidrule(lr){3-4} \cmidrule(lr){5-6}
            & & \textbf{Gap to BKS} & \textbf{PI}
              & \textbf{Gap to BKS} & \textbf{PI}\\
            \midrule
            Symmetric HG 800--1000~\citep{gehring1999parallel}
            & 2167.00 & 4.782 & 5.820 & \textbf{4.574} & \textbf{5.691} \\
            Asymmetric ORTEC~\citep{Kool2022EURO}
            & 740.98 & 2.282 & 1.605 & \textbf{2.140} & \textbf{1.469} \\
            \midrule
            Average
            & 1275.74 & 3.220 & 3.186 & \textbf{3.053} & \textbf{3.052} \\
            \bottomrule
        \end{tabular}%
    }
\end{table}

\begin{figure}[!htbp]
    \centering
    \includegraphics[width=0.98\textwidth]{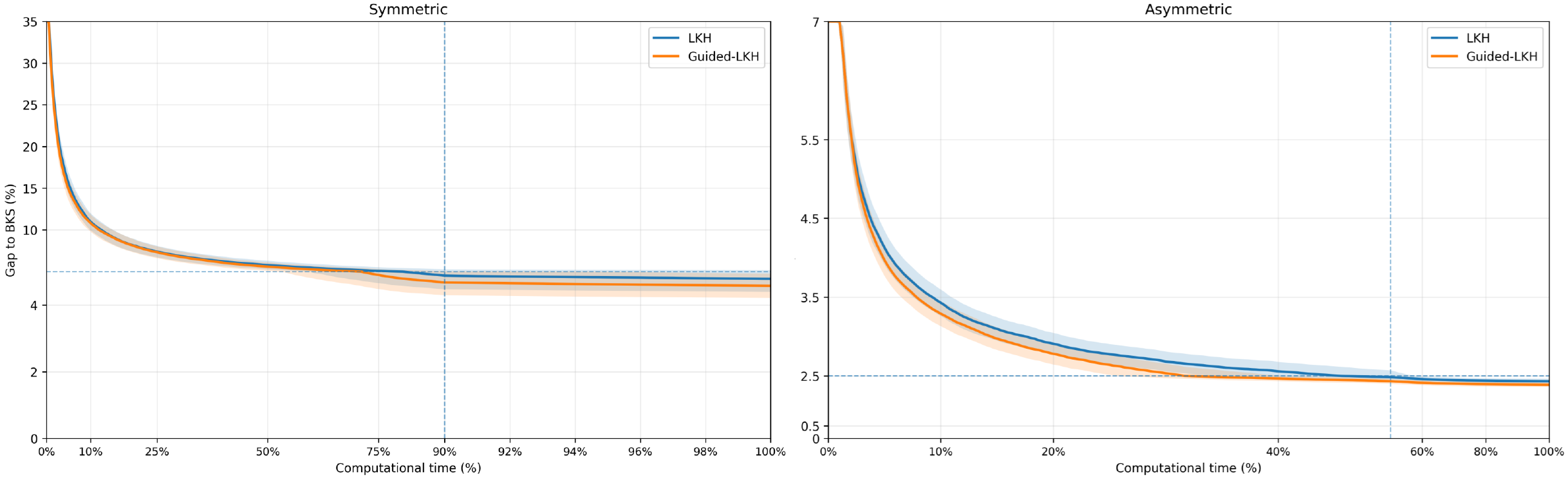}
    \caption{Convergence comparison between the proposed mechanism and the baseline on symmetric VRPTW (left) and asymmetric VRPTW (right), showing average gap to BKS over computational budget. Shaded regions indicate variability among runs.} \label{fig:convergence-vrptw}
\end{figure}

\begin{figure}[!htbp]
    \centering
    \includegraphics[width=0.98\textwidth]{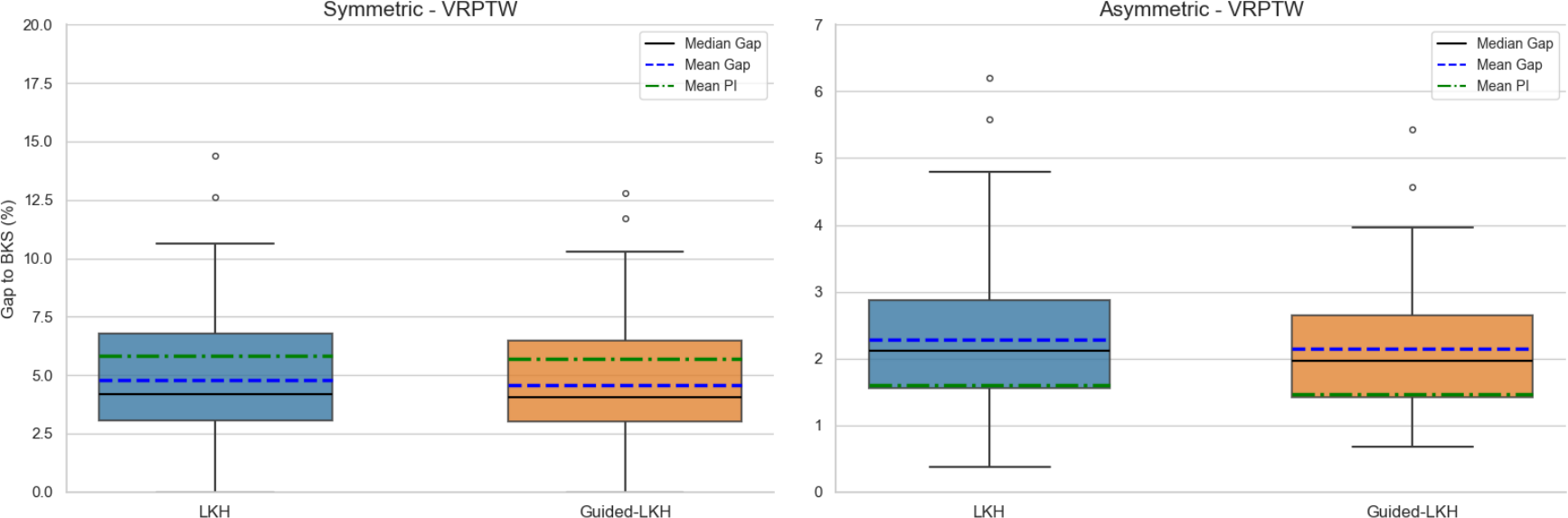}
    \caption{Distribution of the gaps to BKS on symmetric VRPTW (left) and asymmetric VRPTW (right). Dashed lines indicate mean values of the resulted BKS.} \label{fig:boxplot-vrptw} 
\end{figure}

As reported in \Cref{table:vrptw}, Guided-LKH3 reduces the mean final gap to the BKS by 4.35\% on symmetric VRPTW and by 6.20\% on asymmetric VRPTW relative to LKH3. The corresponding reductions in mean PI are 2.22\% and 8.47\%, respectively, indicating improved average solution quality throughout refinement. One-sided paired Wilcoxon signed-rank tests indicate statistically significant improvements in the final gaps on both benchmarks at $\alpha=0.05$, with $p=0.0033$ for symmetric VRPTW and $p=0.0010$ for asymmetric VRPTW. \Cref{fig:convergence-vrptw} shows how the mean gap to the BKS evolves during optimization processes. \Cref{fig:boxplot-vrptw} compares the distributions of final gaps for the two solvers. These results suggest that the selector $f_{\theta}$ is able to guide local search on both time-window benchmarks even though it does not explicitly encode customer node time windows. These findings suggest that the learned edge-preservation mechanism remains effective under additional routing constraints, even though the selector does not explicitly encode customer time windows during inference stage and optimization.

\begin{figure}[!htbp]
    \centering
    \includegraphics[width=1\textwidth]{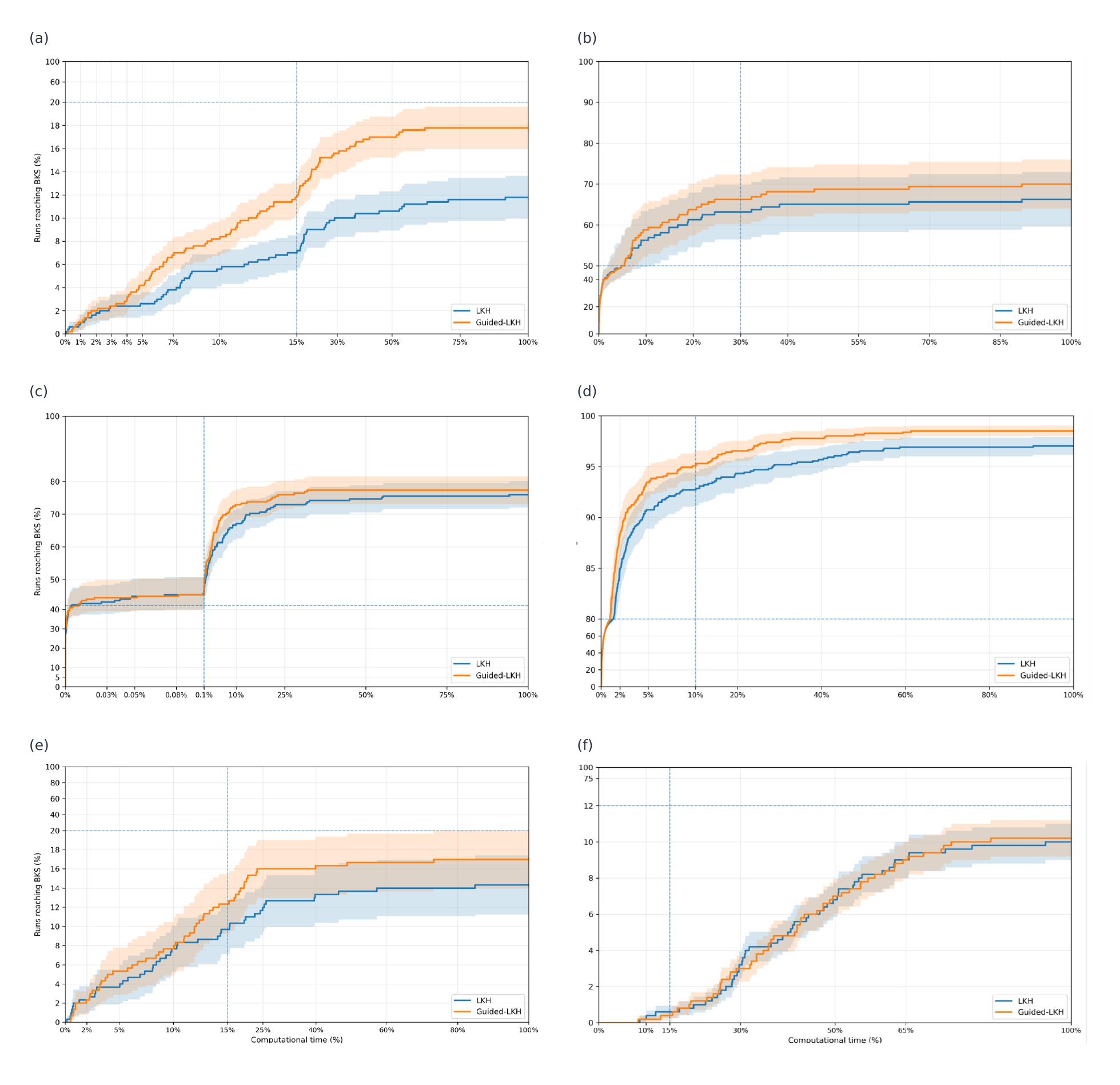}
    \caption{BKS attainment of the proposed mechanism and the baseline over computational budget on (a) CVRP, (b) ACVRP, (c) TSP, (d) ATSP, (e) symmetric VRPTW, and (f) asymmetric VRPTW. Shaded regions indicate variability among runs.} \label{fig:bks-attainment}
\end{figure}

        Lastly, \Cref{fig:bks-attainment} illustrates the attainment of BKS over time for baseline LKH3 and the proposed Guided-LKH3 mechanism in all six variants of the benchmark problem. A higher curve indicates that the solver reaches the BKS more frequently by a given point in the search. These plots complement the mean final gap and PI results by showing how consistently each solver attains the Best-Known Solution within the allocated computational budget. By the time limit, the proposed Guided-LKH3 achieves a higher BKS attainment rate than baseline LKH3 on all six variants of the benchmark problem. Overall, although the magnitude of the improvements varies across routing variants, the proposed mechanism generally improves solution quality and search performance.

\section{Conclusion}
\label{sec:conclusion}
    We presented a GNN-based guidance edge-preservation mechanism that learns which edges in an incumbent solution should preferably be retained during subsequent LKH search optimization processes. The proposed mechanism aims to preserve promising structural components of the incumbent solution by reducing the likelihood of their removal during the search process, while maintaining the original LKH search procedure without introducing modifications to its underlying optimization framework. Computational experiments demonstrate that the proposed hybrid mechanism achieves lower average gaps to BKS and lower mean primal integral values than the baseline across all six evaluated routing variants. 
    
    Compared with existing learning-based approaches, the proposed mechanism also delivers competitive solution quality under identical experimental procedures and computational budgets. The results of the Wilcoxon statistical tests further confirm statistically significant improvements in terms of the resulting gaps to BKS for CVRP, ACVRP, and both symmetric and asymmetric VRPTW benchmark instance sets. Furthermore, the experimental results demonstrate the effectiveness and applicability of the proposed mechanism across different instance sizes, routing constraints, and cost structures. Overall, these findings indicate that preserving promising edges from incumbent solutions offers an alternative approach to guiding $k$-opt search, improving solution quality while retaining the original search process and avoiding the need to replace the underlying baseline optimization algorithm.
    
    \paragraph{\textit{Limitations and future work.}}
        Although this study covers several routing variants with different constraints, the evaluation is conducted using standardized instances. While these benchmarks provide a systematic basis for assessing the performance, they may not fully capture the complexity and variability encountered in practical transportation systems. Future work will therefore extend the evaluation to real-world transportation scenarios and application-specific characteristics. In addition, the proposed mechanism will be further adapted to account for practical requirements, thereby improving its applicability to  real-world routing and logistics problems.

\printbibliography

\end{document}